\documentclass[10pt,twocolumn,letterpaper]{article}
\usepackage[T1]{fontenc}
\usepackage[pagenumbers]{cvpr}
\usepackage{graphicx}
\usepackage{amsmath,amssymb}
\usepackage{booktabs,multirow}
\usepackage[pagebackref,breaklinks,colorlinks,hyperfootnotes=false]{hyperref}
\usepackage[capitalize]{cleveref}
\crefname{section}{Sec.}{Secs.}
\Crefname{section}{Section}{Sections}
\crefname{table}{Tab.}{Tabs.}
\newcommand{\datasetyear}[2]{\nocite{#1}\hyperlink{cite.#1}{#2}}
\newcommand{\authsep}{\quad}
\begin{document}
\title{3D Texture Restoration based Pair-Data Generation for Dental Implant Planning}

\author{%
Xinquan Yang$^{1,*}$\authsep Kun Tang$^{2,*}$\authsep
Jianfeng Ren$^{3,\dagger}$\authsep Xin Chen$^{4}$\authsep Kian Ming Lim$^{3}$\\[2pt]
Wen Ma$^{5}$\authsep He Meng$^{6}$\authsep
Linlin Shen$^{1,\dagger}$\authsep Yongqiang Deng$^{6}$\\[5pt]
{\footnotesize $^1$School of Artificial Intelligence, Shenzhen University, Shenzhen, China}\\
{\footnotesize $^2$College of Computer Science and Software Engineering, Shenzhen University, Shenzhen, China}\\
{\footnotesize $^3$School of Computer Science, University of Nottingham Ningbo China, Ningbo, China}\\
{\footnotesize $^4$School of Computer Science, University of Nottingham, Nottingham, United Kingdom}\\
{\footnotesize $^5$Department of Digital Center of Stomatology, The Affiliated Stomatology Hospital,}\\[-1pt]
{\footnotesize Kunming Medical University, Kunming, China}\\
{\footnotesize $^6$Department of Stomatology, Shenzhen University General Hospital, Shenzhen, China}%
}
\maketitle
{\let\thefootnote\relax\footnotetext{%
$^*$Xinquan Yang and Kun Tang contributed equally to this work.\\
$^\dagger$Corresponding authors: Jianfeng Ren
(\href{mailto:jianfeng.ren@nottingham.edu.cn}{jianfeng.ren@nottingham.edu.cn})
and Linlin Shen (\href{mailto:llshen@szu.edu.cn}{llshen@szu.edu.cn}).}}

\vspace{-1em}
\begin{abstract}
Implants are absent from preoperative cone-beam computed tomography (CBCT), and commercial planning software often restricts access to planned implant coordinates. To obtain training labels, registration-based methods align paired scans and transfer the positions of visible implants from postoperative to preoperative CBCT. This requires paired acquisitions and makes the labels sensitive to registration errors. Registration-free masking retains the postoperative labels but obscures local anatomy relevant to planning. In this paper, we propose an implant-removal paradigm that uses 3D texture restoration to generate image--label training pairs without paired-scan registration. Each pair consists of a postoperative CBCT scan restored at the implant site and its original implant-position annotation in the same coordinate system. To realize this paradigm, we develop UnImplant, a 3D latent diffusion restoration network. Dual-context conditioning (DCC) guides latent generation with local and target-occluded whole-jaw features. A known-region anchored decoder (KAD) complements this conditioning by directly injecting observed tissue features as multiscale volumetric residuals during image reconstruction, improving texture consistency and boundary continuity. The restored postoperative scans are used to train downstream networks, which are evaluated directly on real preoperative CBCT. We also introduce and will publicly release ImplantAtlas, the first public multi-center CBCT dataset for dental implant planning, comprising 2,566 scans from three clinical centers. Extensive experiments on ImplantAtlas demonstrate the effectiveness of our implant-removal paradigm and highlight its potential for dental implant planning.
\end{abstract}
\par

\begin{figure}[!t]
\centering
\includegraphics[width=\linewidth]{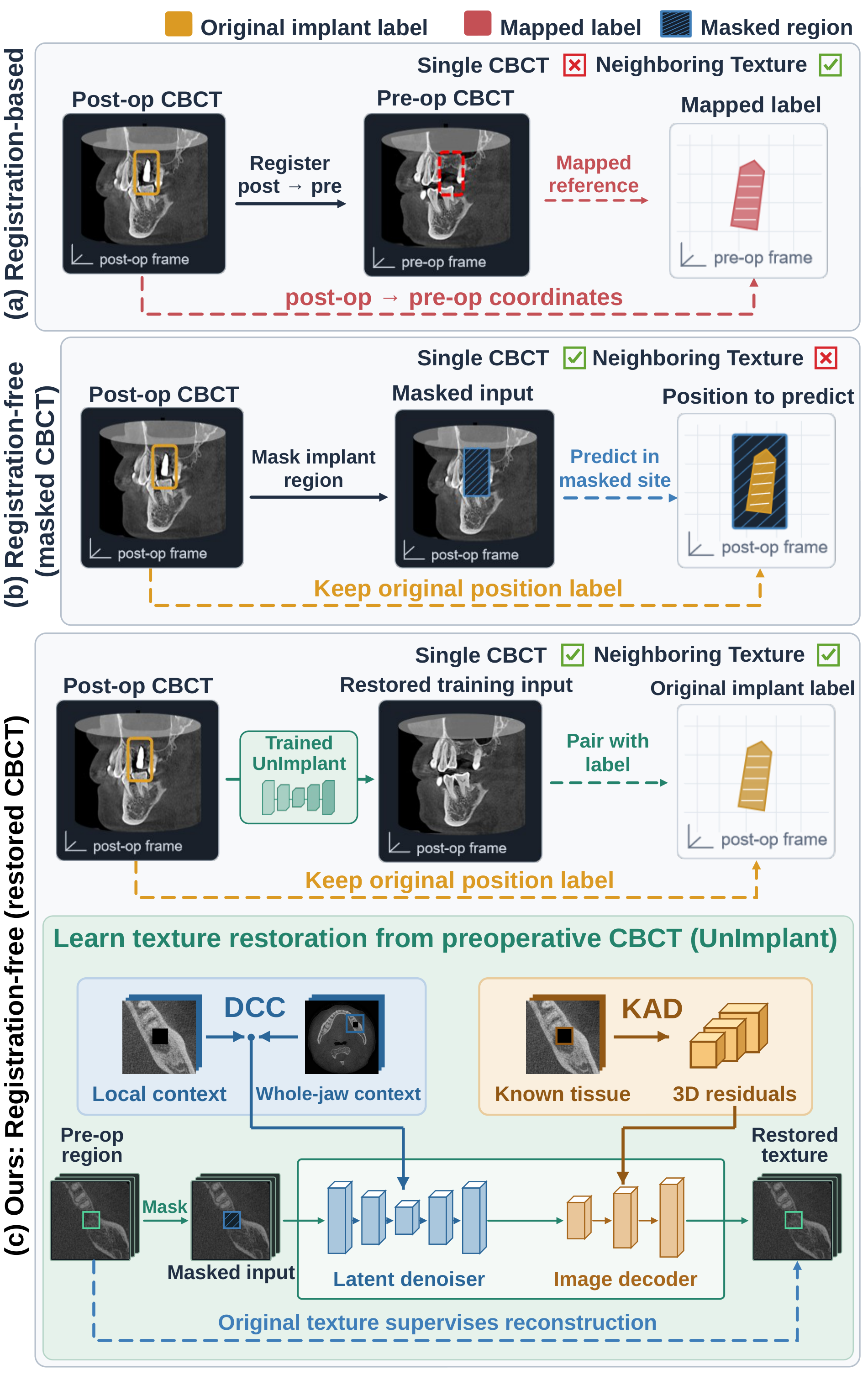}
\caption{Different training paradigms for dental implant planning.}
\label{fig:overview}
\end{figure}

\section{Introduction}
Dental implant planning determines the three-dimensional position, orientation, and insertion depth of an implant at a missing-tooth site to support a prosthetic restoration. A suitable placement must account for the available bone and its relationship to adjacent teeth and critical anatomical structures~\cite{galanis2007computer}. Cone-beam computed tomography (CBCT) provides the volumetric information needed to assess these spatial relationships~\cite{kurt2021deep}. Translating this information into a placement plan requires substantial manual effort and clinical experience~\cite{yang2024simplify}. Learning-based methods therefore seek to predict candidate implant placements from CBCT, providing an initial plan for clinician review and refinement~\cite{yang2022implantformer,cai2025intelligent}.

Training these methods requires CBCT images of missing-tooth sites with corresponding implant-position annotations. However, commercial implant-planning software typically restricts direct access to planned implant coordinates, making it difficult to obtain training labels from the planning process~\cite{yang2026registration}. Researchers therefore adopt an indirect strategy: the implant visible in a postoperative scan provides a positional reference, which is transferred to the corresponding preoperative CBCT through image registration~\cite{yang2026registration}. As shown in Fig.~\ref{fig:overview}(a), this procedure associates the preoperative anatomical input with an implant label mapped from postoperative coordinates. Such pairs are difficult to obtain because routine implant follow-up generally relies on intraoral radiographs, with postoperative CBCT used for specific indications such as suspected implant malposition~\cite{benavides2026radiography}. Even when paired scans are available, registration errors introduce uncertainty into the transferred labels.

To overcome these constraints, researchers have proposed registration-free approaches that construct training examples directly from postoperative CBCT~\cite{yang2026registration,yang2026implantmamba}. As illustrated in Fig.~\ref{fig:overview}(b), the implant-containing region is masked to hide the visible implant, and the original annotation supervises position prediction from the remaining anatomy. Because the input and label share the postoperative coordinate system, this strategy avoids cross-scan label transfer and admits scans without paired preoperative acquisitions. However, masking also removes local anatomical information, such as the mandibular canal and the morphology of adjacent tooth roots, which are important for dental implant planning. The benefit of registration-free supervision is thus obtained at the cost of losing local implant-relevant anatomical information.

In this paper, we propose an \textbf{implant-removal paradigm} that uses 3D texture restoration to generate image--label training pairs without paired-scan registration. As illustrated in Fig.~\ref{fig:overview}(c), we fill the target implant region in postoperative CBCT with synthesized tissue and pair the restored volume with its unchanged implant-position annotation in the original postoperative coordinates. Generating tissue that is consistent with the observed surroundings requires effective use of anatomical context throughout generation and reconstruction. During latent generation, local regions of interest (ROIs) provide nearby tissue cues but lack the whole-jaw context needed to constrain restoration at a particular site. During decoding, even context-guided latents may lack fine spatial and intensity cues lost through compression, leading to texture mismatches and discontinuities at the restoration boundary.

To address these challenges, we develop \textbf{UnImplant}, a 3D diffusion restoration network that uses anatomical context at two complementary stages to synthesize tissue at the target implant site in postoperative scans. For latent generation, dual-context conditioning (DCC) combines visible local features with target-occluded whole-jaw features to provide both nearby tissue cues and broader anatomical guidance. For image reconstruction, a known-region anchored decoder (KAD) provides a direct pathway from observed tissue to the decoder, injecting multiscale volumetric residuals to supplement compressed latent features and improve texture consistency and boundary continuity.

Our main contributions are threefold:
\begin{enumerate}
\item We propose an implant-removal paradigm that generates image--label training pairs from postoperative CBCT without paired-scan registration. The resulting pairs retain the original implant-position labels and supply local tissue cues, improving implant endpoint localization on real preoperative CBCT.
\item We develop UnImplant, a 3D diffusion restoration network with complementary context pathways: DCC guides latent generation with local and whole-jaw features, while KAD directly injects observed tissue features during decoding to improve texture consistency and boundary continuity.
\item We introduce and will publicly release ImplantAtlas, the first public multi-center CBCT dataset for dental implant planning, comprising 2,566 CBCT scans from three clinical centers. Experiments on ImplantAtlas validate the effectiveness of our method for implant localization on real preoperative CBCT.
\end{enumerate}

\section{Related Work}
\subsection{Registration-based Supervision}
Registration-based supervision constructs an image-label pair by aligning a postoperative CBCT volume to its preoperative counterpart and transferring the implant annotation through the estimated transformation~\cite{yang2026registration}. The preoperative scan provides the anatomical input, while the mapped annotation specifies the reference implant placement. This procedure supplies training targets when directly usable annotations from clinical planning software are unavailable.

Preoperative CBCT predictors differ in how they represent the implant placement. ImplantFormer~\cite{yang2022implantformer} predicts implant centers from axial crown slices and fits a centerline toward the root region. Cai et al.~\cite{cai2025intelligent} use nnU-Net to predict a volumetric implant mask and refine its geometry. ImplantPlanNet~\cite{yang2026implantplannet} estimates implant position, orientation, length, and diameter from local patches around candidate sites. Regardless of the prediction architecture, when labels are obtained through registration, training depends on the availability of paired scans and the accuracy of their alignment.

\subsection{Registration-free Supervision}
Mask-based registration-free methods construct training pairs by masking implant-containing regions in postoperative CBCT and retaining the original position annotations. This avoids paired-scan registration and enables prediction from the remaining anatomy. RegFreeNet~\cite{yang2026registration} uses neighboring anatomical context and auxiliary slope supervision for implant localization. ImplantMamba~\cite{yang2026implantmamba} models long-range anatomical dependencies with Mamba for position prediction. However, masking still removes local anatomical information relevant to implant planning.

\subsection{Diffusion-based Image Inpainting}
Denoising diffusion models learn image generation through iterative noise removal~\cite{ho2020denoising}. RePaint incorporates observed regions into this process for image inpainting~\cite{lugmayr2022repaint}, while latent diffusion reduces computation by operating in a compressed representation~\cite{rombach2022latent}. ControlNet adds trainable conditional residual branches to a pretrained denoiser~\cite{zhang2023controlnet}. For medical volumes, 3D MedDiffusion provides a Patch-Volume Autoencoder, a dual-stream denoiser, and ControlNet-based task adaptation~\cite{wang2024meddiffusion}. In dental imaging, Tooth-Diffusion conditions CBCT synthesis on tooth-presence attributes and demonstrates tooth addition and removal~\cite{said2025toothdiffusion}.

Context-aware decoding provides a complementary route to recovering details lost through latent compression. Asymmetric VQGAN extracts multiscale features from known image regions and merges them with decoder features through mask-guided blending, while retaining the pretrained encoder and diffusion model~\cite{zhu2023asymmetric}. UniRestore restores degraded encoder features and introduces task-specific prompts and residual feature fusion to adapt a diffusion prior to perceptual and downstream objectives~\cite{chen2025unirestore}.

\subsection{CBCT Datasets}
Table~\ref{tab:dataset_comparison} compares public CBCT datasets by annotation task. The dataset of Cipriano et al.~\cite{cipriano2022deep} and the original ToothFairy benchmark~\cite{bolelli2024segmenting} focus on inferior alveolar canal segmentation. ToothFairy2 and ToothFairy3 broaden anatomical coverage to multiple maxillofacial structures, with labels for 42 and 77 classes, respectively~\cite{bolelli2025segmenting,lumetti2026toothfairy3}. In tooth segmentation, the dataset of Cui et al.~\cite{cui2022fully} supports delineation of teeth and alveolar bone, CTooth~\cite{cui2022ctooth} provides tooth masks, and STSR~\cite{wang2025miccai} targets tooth and pulp canal segmentation alongside CBCT-to-intraoral scan registration. These datasets do not specify reference implant placements at edentulous sites. ImplantFairy provides implant-position annotations from a single clinical center for registration-free learning~\cite{yang2026registration}. ImplantAtlas extends this setting to three clinical centers, using two for training and reserving real preoperative CBCT from the third for cross-center evaluation.

\begin{table}[!t]
\centering
\caption{Comparison of existing public CBCT datasets.}
\label{tab:dataset_comparison}
\footnotesize
\setlength{\tabcolsep}{1.4pt}
\renewcommand{\arraystretch}{1.14}

\begin{tabular*}{\columnwidth}{@{\extracolsep{\fill}}lcllrc@{}}
\toprule
\textbf{Dataset} & \textbf{Year} & \textbf{Country} & \textbf{Task} & \textbf{Size} &
\shortstack{\textbf{Multi-}\\\textbf{center}} \\
\midrule
Cipriano et al. & \datasetyear{cipriano2022deep}{2022} & ITA &
  \multirow{2}{*}{\shortstack[l]{Mandibular\\canal seg.}} & 347 & $\times$ \\
ToothFairy & \datasetyear{bolelli2024segmenting}{2023} & ITA, NL & & 493 & $\checkmark$ \\
ToothFairy2 & \datasetyear{bolelli2025segmenting}{2024} & ITA, NL & \shortstack[l]{Multi-structure\\seg.} & 530 & $\checkmark$ \\
\midrule
Cui et al. & \datasetyear{cui2022fully}{2022} & CHN &
  \multirow{3}{*}{\shortstack[l]{Tooth\\segmentation}} & 150 & $\checkmark$ \\
CTooth & \datasetyear{cui2022ctooth}{2022} & CHN & & 22 & $\times$ \\
STSR & \datasetyear{wang2025miccai}{2025} & CHN & & 730 & $\checkmark$ \\
\midrule
ImplantFairy & \datasetyear{yang2026registration}{2026} & CHN & \multirow{2}{*}{Dental implant}
  & 1,622 & $\times$ \\
ImplantAtlas (ours) & 2026 & CHN & & \textbf{2,566} & $\checkmark$ \\
\bottomrule
\end{tabular*}
\end{table}

\section{ImplantAtlas Dataset}\label{sec:dataset}
To support learning-based dental implant planning, we introduce ImplantAtlas, a multi-center CBCT dataset that will be publicly released. Its postoperative scans and implant-position annotations support the construction of registration-free training examples, while real preoperative scans enable evaluation in the intended planning setting. With data from three clinical centers and a held-out external cohort, the dataset also provides a basis for assessing generalization across centers.

\subsection{Dataset Acquisition}
ImplantAtlas comprises CBCT scans collected from three different clinical centers for dental implant planning. Center~1 contributes 1,913 scans from 1,078 patients, Center~2 contributes 551 scans from 280 patients, and Center~3 contributes 102 selected scans from 86 patients with one or two annotated implants. We reserve Center~3 exclusively for zero-shot external evaluation, excluding its data from restoration and downstream training. Centers~1 and~2 support downstream training and internal testing, together providing 2,464 unique scans from 1,358 patients. Their preoperative and postoperative lists contain 902 and 1,568 scans, respectively.

All sensitive personal identifiers were removed before dataset assembly, retaining only de-identified imaging data and basic demographic variables (sex and age). In the two-center planning cohort, the overall male proportion is 49.18\%, with proportions of 51.12\% at Center~1 and 41.48\% at Center~2. Ages range from 17 to 86 years (mean $\pm$ standard deviation: $43.9\pm13.2$ years). The most frequent age group is 30--40 years at Center~1 (28.5\%) and 50--60 years at Center~2 (32.8\%). In the selected Center~3 cohort, 46.51\% of patients are male, and ages range from 18 to 72 years ($40.9\pm13.3$ years). The most frequent age groups are 30--40 years (35.3\%) and 20--30 years (17.6\%).
% Author-supplied downstream-only summaries supersede earlier combined upstream/downstream center statistics. Upstream restoration demographics are described separately in Sec. 4.1. Center 3 demographics refer to the selected 102-scan cohort. Dataset distributions are described in text; the proposed distribution figure was cancelled by the author. Ethics coverage and scanner parameters remain to be supplied. Acquisition dates omitted as requested.

\subsection{Implant-Position Annotation}\label{sec:annotation}
Implant-position annotations are first established on postoperative CBCT, where the implants are visible. Each implant instance is represented by the crown-side entry and root-side apex of its long axis in the postoperative image coordinates. For preoperative CBCT, reference labels are obtained by registering the corresponding postoperative volume to the preoperative volume and transferring the postoperative implant annotations using the estimated transformation. The resulting labels are expressed in the preoperative coordinate system. The annotations were reviewed before use. The transferred annotations represent the positions of the implants actually placed and serve as retrospective references for localization on preoperative CBCT.

Registration-free training examples are constructed using the original postoperative annotations. Their endpoint trajectories define the implant-containing regions for texture restoration, and the annotations are retained unchanged as planning labels after restoration. These postoperative image-label pairs therefore require no cross-scan registration, while preoperative reference-label generation uses the registration procedure described above.

\subsection{Dataset Partitions}
In clinical practice, an implant-planning model must predict implant placement from a preoperative CBCT of an edentulous site. To evaluate this intended use, all planning tests use real preoperative CBCT, whereas restored postoperative scans supply labeled training inputs.

Centers~1 and~2 jointly provide 1,266 postoperative CBCT scans with 1,520 implant sites for training: 998 scans from 928 patients with 1,209 sites at Center~1, and 268 scans from 240 patients with 311 sites at Center~2. Real preoperative evaluation comprises 124 scans from 120 patients with 147 sites at Center~1, 37 scans from 33 patients with 42 sites at Center~2, and 22 scans with 33 sites at Center~3. The first two centers thus contribute 161 scans with 189 sites for internal testing, while Center~3 is used exclusively for zero-shot evaluation and contributes no training data. For experiments with preoperative supervision, Centers~1 and~2 additionally provide 741 unique preoperative training scans.

\section{3D Diffusion for Implant Removal}\label{sec:method}
\begin{figure*}[!t]
\centering
\includegraphics[width=\linewidth,height=0.76\textheight,keepaspectratio]{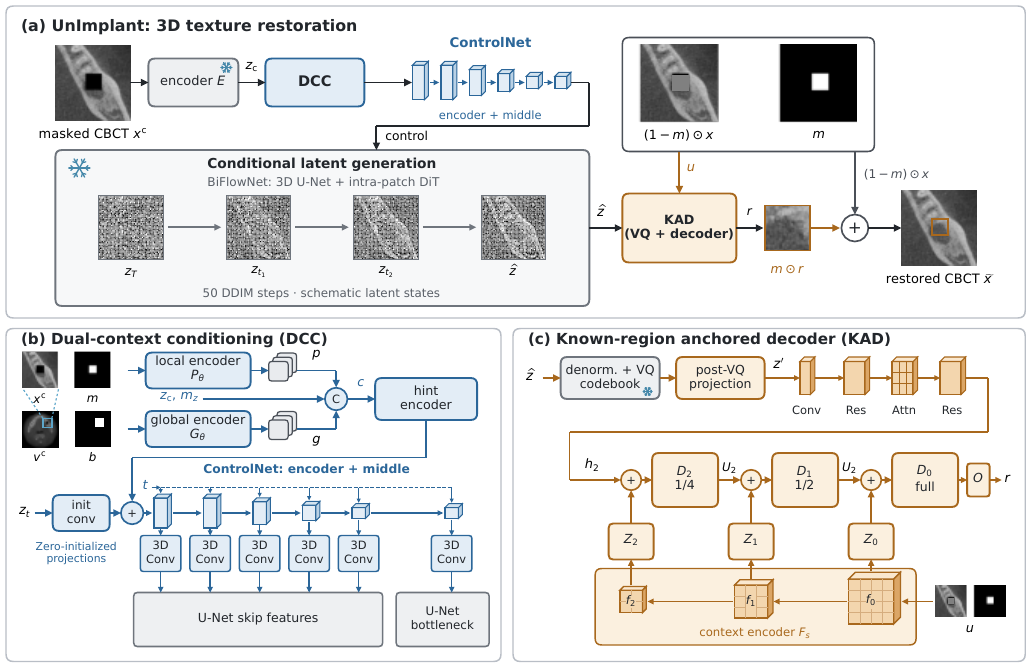}
\caption{Architecture of UnImplant. (a) Conditional latent generation and context-guided decoding restore masked CBCT regions while preserving observed tissue. (b) Dual-context conditioning (DCC) combines local and whole-jaw features to guide denoising. (c) The known-region anchored decoder (KAD) injects observed tissue features as multiscale volumetric residuals. Snowflakes denote frozen components.}
\label{fig:network}
\end{figure*}

To synthesize tissue that is consistent with the surroundings of the of the implant removal region, UnImplant uses anatomical context during both latent generation and image reconstruction (Fig.~\ref{fig:network}). Built on the pretrained generative backbone of 3D MedDiffusion~\cite{wang2024meddiffusion}, it first uses DCC to guide latent generation with local and whole-jaw features, then uses KAD to supplement the generated latents with multiscale observed-tissue features during decoding. These complementary pathways provide contextual guidance while maintaining direct access to tissue details for reconstruction. We train the network on masked edentulous regions in preoperative CBCT and apply it to postoperative implant regions, retaining the original implant-position annotations.

\subsection{Preoperative CBCT Collection for Restoration}\label{sec:restoration_data}
For restoration learning, we collected a separate source cohort of 1,922 preoperative CBCT scans from 1,356 patients at Center~1. This cohort provides edentulous-region texture targets and is registered separately from ImplantAtlas; Centers~2 and~3 are excluded from restoration training. The male proportions are 53.49\% overall and 53.22\%, 58.70\%, and 51.65\% in the training, validation, and test partitions, respectively. Ages range from 13 to 92 years (mean $\pm$ standard deviation: $44.4\pm13.5$ years). The largest training age groups are 30--40 years (28.8\%) and 40--50 years (21.0\%); patients aged 30--50 years account for 61.6\% of the validation cohort and 56.2\% of the test cohort.

We annotated 3,057 edentulous regions using pairs of three-dimensional points and partitioned the data by patient before sample extraction, keeping repeated scans with the same institutional patient identifier in one partition. After preprocessing, the training set contains 1,735 scans from 1,170 patients with 2,827 annotated regions. The validation and test sets each contain 92 scans from 92 patients, with 103 and 123 annotated regions, respectively.

\subsection{Texture Learning and Latent Representation}
UnImplant learns restoration by masking annotated edentulous regions in preoperative CBCT and reconstructing their original tissue. Let $x\in[-1,1]^{D\times H\times W}$ denote a local CBCT volume containing an annotated region and $m\in\{0,1\}^{D\times H\times W}$ its restoration mask, where $m=1$ marks the target region. The annotated point pair defines the centerline of a tubular mask. The masked generator input $x^{\mathrm{c}}$ and decoder context $u$ are
\begin{equation}
\begin{aligned}
x^{\mathrm{c}}&=(1-m)\odot x-m,\\
u&=\operatorname{cat}\big((1-m)\odot x,\,m\big).
\end{aligned}
\label{eq:corrupted_context}
\end{equation}
Here $\odot$ denotes elementwise multiplication and $\operatorname{cat}$ denotes channel concatenation. The generator input fills the target region with $-1$, while the decoder context pairs the zero-masked image with the restoration mask.

We use the frozen encoding pathway of the Patch-Volume Autoencoder from 3D MedDiffusion~\cite{wang2024meddiffusion} to represent the clean and masked volumes in a shared latent space. Let $E$ denote its patchwise encoder, pre-quantization projection, and codebook-range normalization, with encoded patches assembled according to their spatial positions:
\begin{equation}
z_0=E(x),\qquad z_{\mathrm{c}}=E(x^{\mathrm{c}}).
\end{equation}
The clean latent $z_0$ is used in the forward diffusion process, while $z_{\mathrm{c}}$ supplies context for conditional generation. Max pooling maps $m$ to the latent mask $m_z$, marking latent cells that intersect the restoration region.

\subsection{Dual-context Conditioning}
A local CBCT volume provides nearby tissue detail but covers only part of the jaw, leaving latent generation without sufficient context to constrain the restoration relative to the broader anatomy. The proposed DCC module aims to address this limitation by combining local tissue features with whole-jaw context as conditions for diffusion denoising.

\paragraph{Local voxel context.}
A local 3D encoder $P_\theta$ extracts voxel-domain features directly from the masked CBCT volume and restoration mask:
\begin{equation}
p=P_\theta\big(\operatorname{cat}(x^{\mathrm{c}},m)\big).
\end{equation}
The local encoder maps these features to the latent resolution, providing local tissue cues for conditional generation.

\paragraph{Whole-jaw context.}
A global encoder $G_\theta$ receives a whole-scan thumbnail $v$ and an occupancy channel $b$ marking the local volume's bounding box. This channel locates the restoration input within the jaw. The restoration region defined by $m$ is mapped back to source-volume coordinates to construct a corresponding occlusion mask $q$ in the whole-scan thumbnail. To exclude hidden target tissue from the global condition, $q$ covers thumbnail samples whose interpolation support intersects the mapped target bounding box:
\begin{equation}
\begin{aligned}
v^{\mathrm{c}}&=(1-q)\odot v-q,\\
g&=G_\theta\big(\operatorname{cat}(v^{\mathrm{c}},b)\big).
\end{aligned}
\end{equation}
The thumbnail follows the local volume's orientation. The global encoder extracts features describing the broader anatomy, which are resized to the latent grid for concatenation.

\paragraph{Conditional latent generation.}
As illustrated in Fig.~\ref{fig:network}(b), local features $p$ and whole-jaw features $g$ are concatenated with the masked-image latent $z_{\mathrm{c}}$ and latent mask $m_z$ to form the condition
\begin{equation}
c=\operatorname{cat}(z_{\mathrm{c}},m_z,p,g).
\label{eq:combined_condition}
\end{equation}
A hint encoder transforms $c$ into features added to the initial features of a trainable ControlNet branch~\cite{zhang2023controlnet}. This branch copies the encoder and middle blocks of the pretrained U-Net and processes the noisy latent with timestep conditioning. Its multiscale outputs pass through zero-initialized projections and are added to the corresponding U-Net skip and bottleneck features (Fig.~\ref{fig:network}(b)). These residuals guide the frozen BiFlowNet backbone, which combines the 3D U-Net stream with an intra-patch diffusion Transformer stream~\cite{wang2024meddiffusion}.

During training, the forward diffusion process corrupts the clean latent at timestep $t$:
\begin{equation}
z_t=\sqrt{\bar\alpha_t}\,z_0+\sqrt{1-\bar\alpha_t}\,\epsilon,
\quad \epsilon\sim\mathcal N(0,I).
\end{equation}
Here $\bar\alpha_t$ is the cumulative signal-retention coefficient of the diffusion schedule. The controlled denoiser $\epsilon_\theta(z_t,t,c)$ estimates the added noise. As summarized in Fig.~\ref{fig:network}(a), restoration proceeds from Gaussian noise $z_T$ through iterative conditional denoising to obtain $\widehat z$, which is then passed to KAD for decoding.

\subsection{Known-region Anchored Decoder}
Although DCC guides latent generation with anatomical context, the resulting compressed representation may not retain all intensity and texture cues needed to connect the restored site to its surroundings. The proposed KAD aims to introduce a direct pathway from known tissue to the decoder, supplementing the generated latents with observed features during image reconstruction (Fig.~\ref{fig:network}(c)). This complements denoising-stage conditioning by making local tissue details available at multiple decoding resolutions.

The upper pathway denormalizes and quantizes $\widehat z$ with the frozen codebook, then projects it to $z'$. An initial 3D convolution, followed by two residual blocks with an attention block in between, produces the decoder feature $h_2$. The lower pathway encodes the observed-tissue context $u$ into $f_s=F_s(u)$ at full, half, and quarter resolution ($s=0,1,2$). This supplies coarse anatomical context and finer tissue cues at corresponding reconstruction stages, while 3D convolutions incorporate information from neighboring slices.

At each scale, the context features provide a learned residual correction to the latent-derived decoder features, as indicated by the addition nodes in Fig.~\ref{fig:network}(c):
\begin{equation}
a_s=D_s\big(h_s+Z_s(f_s)\big),\quad s\in\{2,1,0\}.
\label{eq:kad_injection}
\end{equation}
Here $h_s$ and $a_s$ are the incoming and updated decoder features, and $Z_s$ matches the context and decoder channels. Zero initialization of $Z_s$ preserves the pretrained decoder's output at the start of adaptation, allowing context-dependent corrections to be learned from that initial mapping. The transitions $U_2$ progressively upsample the features, and the output projection produces $r=O(a_0)$.

To preserve observed anatomy outside the restoration region, the composition step in Fig.~\ref{fig:network}(a) combines the generated interior with the original exterior:
\begin{equation}
\widetilde x=m\odot r+(1-m)\odot x.
\label{eq:composite}
\end{equation}

\subsection{Two-stage Optimization}
We first learn conditional latent generation and then adapt the decoder to reconstruct tissue from its outputs, keeping the encoding pathway and codebook fixed across both stages.

\paragraph{Diffusion adaptation.}
We optimize DCC and ControlNet while freezing the pretrained denoiser. To prevent the relative contribution of the restoration region from being determined by its size, we normalize noise-prediction errors separately inside and outside the latent mask:
\begin{equation}
\begin{aligned}
\mathcal L_{\mathrm{diff}}=\mathbb E\Bigg[&
\lambda_h\frac{\|m_z\odot e\|_1}{\|m_z\|_1}\\
&+(1-\lambda_h)\frac{\|(1-m_z)\odot e\|_1}{\|1-m_z\|_1}\Bigg],
\end{aligned}
\label{eq:diffusion_loss}
\end{equation}
where $e=\epsilon-\epsilon_\theta(z_t,t,c)$ and $\lambda_h$ controls the balance between the two regions. The expectation is over training samples, diffusion timesteps, and Gaussian noise, with $m_z$ broadcast over latent channels.

\paragraph{Decoder adaptation.}
We then freeze the conditional generator and train KAD on a mixture of clean encoded latents and generator-perturbed latents. Clean latents anchor reconstruction to observed tissue, while perturbed latents expose the decoder to variation introduced by the denoiser. The latter are obtained by partially noising clean latents and applying conditional DDIM denoising~\cite{song2021ddim,meng2022sdedit}. We update the decoder, post-quantization projection, and context pathway, together with a training-only discriminator.

To supervise the interface between generated and observed tissue, a band loss measures reconstruction error within the target region and its immediate exterior:
\begin{equation}
\mathcal L_{\mathrm{band}}=\frac{1}{DHW}\sum_j w_j|r_j-x_j|,
\quad w=\operatorname{Dilate}(m,\rho),
\end{equation}
where $\rho$ is the dilation radius. This term acts on the raw reconstruction $r$ before composition, supervising both sides of the restoration boundary. Perceptual and adversarial supervision instead evaluate the composed volume $\widetilde x$, corresponding to the image used for downstream planning. 

The perceptual loss $\mathcal L_{\mathrm{perc}}$ encourages texture and structural similarity in a pretrained feature space, complementing the voxel-intensity supervision of $\mathcal L_{\mathrm{band}}$. We compute it with frozen VGG-based LPIPS~\cite{zhang2018perceptual} on corresponding slices of the composed volume $\widetilde x$ and reference $x$:
\begin{equation}
\mathcal L_{\mathrm{perc}}=
\sum_{o\in\mathcal P}\frac{1}{|\mathcal S_o|}
\sum_{k\in\mathcal S_o}d_{\mathrm{VGG}}(\widetilde x_{o,k},x_{o,k}),
\label{eq:perceptual_loss}
\end{equation}
where $\mathcal P=\{\mathrm{ax},\mathrm{cor},\mathrm{sag}\}$ denotes the three orthogonal planes, $\mathcal S_o$ contains randomly sampled slice indices for plane $o$, and $d_{\mathrm{VGG}}$ is the fixed LPIPS distance. The loss averages slice distances within each plane and sums the three plane-wise terms.

A volumetric patch discriminator $A$, trained with a hinge loss, provides $\mathcal L_{\mathrm{adv}}=-\mathbb E[A(\widetilde x)]$. The feature-matching term $\mathcal L_{\mathrm{FM}}$ averages the mean absolute differences between corresponding discriminator feature maps of $\widetilde x$ and $x$. The combined decoder objective is
\begin{equation}
\begin{aligned}
\mathcal L_{\mathrm{KAD}}={}&\alpha\mathcal L_{\mathrm{band}}
+\beta\mathcal L_{\mathrm{perc}}\\
&+\gamma\mathcal L_{\mathrm{adv}}+\delta\mathcal L_{\mathrm{FM}},
\end{aligned}
\end{equation}
where $\alpha$, $\beta$, $\gamma$, and $\delta$ balance tissue reconstruction, perceptual similarity, adversarial realism, and discriminator feature matching. Losses are averaged over training samples.

\subsection{Generation of Image--Label Training Pairs}
Following the paradigm in Fig.~\ref{fig:overview}(c), we use the trained UnImplant model to generate image--label training pairs from postoperative CBCT. For each volume $V_i$, its original implant annotations $y_i$ define the removal regions. UnImplant synthesizes tissue within these regions and blends it into the original volume while preserving the observed exterior. The restored volume $\widetilde V_i$ retains the postoperative coordinate system and is paired with the unchanged annotation $y_i$. The resulting image--label pairs $(\widetilde V_i,y_i)$ are used to train the implant-planning network. The downstream network is then evaluated directly on real preoperative CBCT.

\section{Experiments}
\subsection{Evaluation Metrics}\label{sec:evaluation_protocol}
\paragraph{Restoration quality.}
We assess restoration through reconstruction fidelity, perceptual quality, texture detail, and boundary continuity, following the metric groups in Tables~\ref{tab:upstream} and~\ref{tab:ablation}. Reconstruction fidelity is measured by masked MAE, PSNR, and mask-weighted 3D SSIM~\cite{wang2004ssim}, which quantify intensity and structural agreement with the reference. Perceptual quality is assessed using axial, coronal, and sagittal LPIPS~\cite{zhang2018perceptual} (LPIPS-ax/cor/sag) on mask-centered slices that include visible context, together with unpaired and paired Inception discriminative scores (U-IDS and P-IDS)~\cite{zhao2021comodgan} for distributional similarity. For $n$ evaluation pairs, let $(\mathbf f_i^{\mathrm{real}},\mathbf f_i^{\mathrm{rest}})$ denote paired Inception-v3 features and $d(\cdot)$ the score of a linear classifier, positive for the real class:
\begin{equation}
\begin{aligned}
\mathrm{U\mbox{-}IDS}&=\frac{1}{2n}\sum_{i=1}^{n}\Big[
\mathbf{1}\{d(\mathbf f_i^{\mathrm{real}})<0\}\\[-2pt]
&\hspace{30mm}+\mathbf{1}\{d(\mathbf f_i^{\mathrm{rest}})>0\}\Big],\\
\mathrm{P\mbox{-}IDS}&=\frac{1}{n}\sum_{i=1}^{n}
\mathbf{1}\{d(\mathbf f_i^{\mathrm{rest}})>d(\mathbf f_i^{\mathrm{real}})\}.
\end{aligned}
\label{eq:ids_metrics}
\end{equation}

To assess texture detail through high-frequency amplitude, let $x$, $\widehat x$, and $m$ denote the reference, prediction, and restoration mask, with $N_m=\sum_i m_i$. We retain the reference exterior as $\bar x=m\odot\widehat x+(1-m)\odot x$ and compute
\begin{equation}
\begin{aligned}
H(v)&=\frac{1}{N_m}\sum_i m_i\left|v_i-\mathcal A_{xy}(v)_i\right|,\\
R_{\mathrm{hf}}&=\frac{H(\bar x)}{\max(H(x),10^{-8})},
\end{aligned}
\label{eq:high_frequency_metric}
\end{equation}
where $\mathcal A_{xy}$ is a $3\times3$ axial mean filter applied before mask selection.

For boundary continuity, Seam measures the signed difference between the restored and reference mean intensity jumps across the restoration boundary. For face-adjacent voxel pairs $\mathcal E_{\partial m}$ crossing the mask boundary along the three axes, we compute
\begin{equation}
\begin{aligned}
S(v)&=\frac{1}{|\mathcal E_{\partial m}|}
\sum_{(i,j)\in\mathcal E_{\partial m}}|v_i-v_j|,\\
\mathrm{Seam}&=S(\widehat x)-S(x).
\end{aligned}
\label{eq:seam_metric}
\end{equation}
\paragraph{Implant-planning accuracy.}
We use Dice for volumetric overlap and report three geometric measures: Entry (mm), Apex (mm), and Angle ($^\circ$). Entry and Apex refer to the crown-side entry point and root-side apex, respectively. Predicted sites are connected components of the foreground mask; components without valid geometry are excluded. Coordinates are mapped to physical millimeters using the image affine. A component's principal axis identifies the outermost 15\% of its longitudinal extent at either end, whose voxel centroids define its predicted endpoints. Reference endpoints come from the registration-transferred annotations (Sec.~\ref{sec:annotation}). Predicted and reference sites are associated by Hungarian assignment using center distance, without a distance cutoff.

After aligning the predicted endpoint direction with the annotated entry-to-apex direction, let $\mathbf p_{\mathrm{entry}}^p,\mathbf p_{\mathrm{apex}}^p$ and $\mathbf p_{\mathrm{entry}}^g,\mathbf p_{\mathrm{apex}}^g$ denote corresponding predicted and reference endpoints. Their localization errors are
\begin{equation}
\begin{aligned}
E_{\mathrm{entry}}&=\bigl\|\mathbf p_{\mathrm{entry}}^p-\mathbf p_{\mathrm{entry}}^g\bigr\|_2,\\
E_{\mathrm{apex}}&=\bigl\|\mathbf p_{\mathrm{apex}}^p-\mathbf p_{\mathrm{apex}}^g\bigr\|_2.
\end{aligned}
\label{eq:planning_endpoint_metrics}
\end{equation}
For $s\in\{p,g\}$, define the unit entry-to-apex direction $\mathbf d_s=(\mathbf p_{\mathrm{apex}}^s-\mathbf p_{\mathrm{entry}}^s)/\|\mathbf p_{\mathrm{apex}}^s-\mathbf p_{\mathrm{entry}}^s\|_2$. Angular error is
\begin{equation}
E_{\mathrm{angle}}=\arccos\!\left(\left|\mathbf d_p^{\mathsf T}\mathbf d_g\right|\right)
\frac{180^\circ}{\pi}.
\label{eq:planning_angle_metric}
\end{equation}
This acute-angle measure is invariant to axis sign; endpoint correspondence is aligned to the reference and does not evaluate independent crown/apex direction classification.

To account for unlocalized sites, we also report the endpoint success rate. Let $\mathcal M$ be the set of GT sites assigned to predictions and $N_{\mathrm{GT}}$ the total number of GT sites. Then
\begin{equation}
\mathrm{SR}_{<5}=\frac{100}{N_{\mathrm{GT}}}\sum_{j\in\mathcal M}
\mathbf{1}\!\left\{
\begin{aligned}
E_{\mathrm{entry},j}&<5\,\mathrm{mm},\\[-2pt]
E_{\mathrm{apex},j}&<5\,\mathrm{mm}
\end{aligned}\right\}.
\label{eq:planning_success_rate}
\end{equation}
Both conditions must hold. Unassigned GT sites count as failures; no angular threshold or additional false-positive penalty is applied. In the standard evaluation, geometric errors average all assigned pairs, and Dice averages all scans with zero assigned to empty predictions. The site-prompted external Masked postop comparison instead averages Entry and Apex over predicted sites, assigning a 5\,mm penalty to each unmatched prediction.

\subsection{Implementation Details}\label{sec:implementation}
\paragraph{Restoration network.}
UnImplant takes $64\times192\times192$ local CBCT volumes and $144\times256\times256$ whole-jaw context volumes as input. DCC and ControlNet are optimized with AdamW using a peak learning rate of $10^{-4}$, weight decay $10^{-4}$, and an effective batch size of 16. KAD is subsequently adapted for five epochs using clean and perturbed latents, with a decoder learning rate of $2\times10^{-5}$. We use EMA with decay 0.999 in both stages. Postoperative restoration uses 50 deterministic DDIM steps and blends overlapping predictions within the removal masks while preserving the observed exterior.

\paragraph{Planning networks.}
The planning networks take $128\times128\times128$ CBCT patches as input and are trained with an effective batch size of 32 patches using Dice--cross-entropy loss. Optimization uses AdamW with weight decay $10^{-5}$; single-source training uses a learning rate of $1.4\times10^{-4}$. Sliding-window inference uses $128^3$ windows with 50\% overlap.

\subsection{Restoration Comparison}
To evaluate the restoration performance of UnImplant across different modeling approaches, we compare four groups of baselines: (i) non-diffusion methods (harmonic interpolation and 3D U-Net regression); (ii) 2D diffusion (TRACE~\cite{shao2025trace}); (iii) pseudo-3D diffusion (Pseudo3D~\cite{durrer2024denoising}); and (iv) volumetric 3D diffusion (pixel-space diffusion~\cite{ho2020denoising}, fastWDM3D~\cite{durrer2026fastwdm3d}, LeFusion~\cite{zhang2025lefusion}, and Tooth-Diffusion~\cite{said2025toothdiffusion}). External methods are adapted to CBCT restoration.

\begin{table*}[!t]
\centering
\caption{Quantitative comparison of different methods for CBCT texture restoration.}
\label{tab:upstream}
\footnotesize
\setlength{\tabcolsep}{2.4pt}
\renewcommand{\arraystretch}{1.08}
\begin{tabular*}{\linewidth}{@{\extracolsep{\fill}}lccccccccc@{}}
\toprule
 & \multicolumn{3}{c}{Reconstruction fidelity} & \multicolumn{5}{c}{Perceptual quality} & Texture detail \\
\cmidrule(lr){2-4}\cmidrule(lr){5-9}\cmidrule(lr){10-10}
Method & MAE $\downarrow$ & PSNR $\uparrow$ & SSIM $\uparrow$ &
LPIPS-ax $\downarrow$ & LPIPS-cor $\downarrow$ & LPIPS-sag $\downarrow$ & U-IDS $\uparrow$ & P-IDS $\uparrow$ &
$R_{\mathrm{hf}}\;{\to}\;1$ \\
\midrule
Harmonic           & 0.1570 & 19.95 & 0.295 & 0.352 & 0.455 & 0.447 & 0.008 & 0.000 & 0.067 \\
3D U-Net           & \textbf{0.1015} & \textbf{23.68} & \textbf{0.437} & 0.289 & 0.365 & 0.351 & 0.015 & 0.000 & 0.229 \\
Pixel diffusion    & 0.1636 & 19.58 & 0.255 & 0.100 & \underline{0.126} & \underline{0.129} & \underline{0.184} & \underline{0.080} & \underline{0.945} \\
fastWDM3D          & 0.1417 & 21.05 & 0.344 & 0.219 & 0.268 & 0.244 & 0.018 & 0.004 & 0.444 \\
LeFusion           & 0.2185 & 17.29 & 0.198 & 0.137 & 0.183 & 0.181 & 0.156 & 0.056 & 0.851 \\
Pseudo3D           & 0.2541 & 16.60 & 0.196 & 0.170 & 0.235 & 0.237 & 0.086 & 0.034 & 1.197 \\
Tooth-Diffusion    & \underline{0.1119} & \underline{22.93} & \underline{0.400} & 0.265 & 0.334 & 0.308 & 0.018 & 0.002 & 0.245 \\
TRACE              & 0.1561 & 19.95 & 0.250 & \underline{0.099} & 0.333 & 0.344 & 0.089 & 0.036 & 0.820 \\
\midrule
\textbf{UnImplant (Ours)} & 0.1291 & 21.62 & 0.343 & \textbf{0.067} & \textbf{0.082} & \textbf{0.089} & \textbf{0.364} & \textbf{0.301} & \textbf{0.975} \\
\bottomrule
\end{tabular*}
\end{table*}

\begin{figure*}[!t]
\centering
\includegraphics[width=0.92\textwidth]{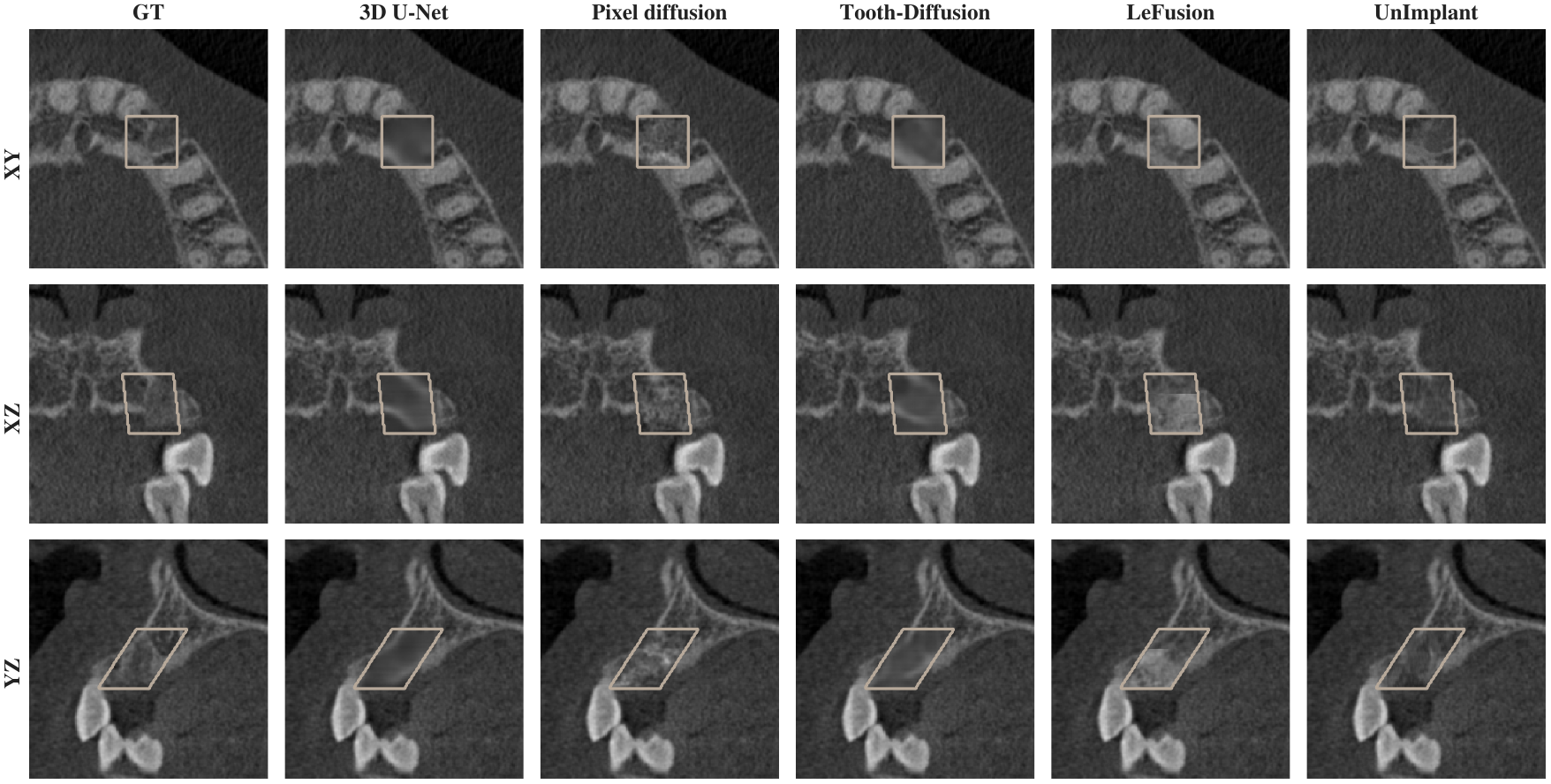}
\caption{Restoration of masked edentulous tissue in a preoperative CBCT scan. Rows show axial (XY), coronal (XZ), and sagittal (YZ) views; columns compare the observed reference (GT), 3D U-Net, pixel diffusion, Tooth-Diffusion, LeFusion, and UnImplant. Outlines mark the restoration regions.}
\label{fig:upstream_qualitative}
\end{figure*}

Table~\ref{tab:upstream} separates reference reconstruction fidelity from perceptual quality and texture detail. For reconstruction fidelity, 3D U-Net achieves the best MAE, PSNR, and SSIM, followed by Tooth-Diffusion. For perceptual quality, UnImplant achieves the lowest LPIPS in all three planes (0.067/0.082/0.089), reducing the next-best scores by 32.3\%, 34.9\%, and 31.0\%, respectively, and obtains the highest U-IDS/P-IDS (0.364/0.301). Among the baselines, TRACE gives the lowest axial LPIPS (0.099), while pixel diffusion yields the best coronal/sagittal LPIPS and IDS, outperforming fastWDM3D and LeFusion on these measures. For texture detail, UnImplant achieves an $R_{\mathrm{hf}}$ of 0.975, compared with 0.945 for pixel diffusion. Harmonic interpolation, 3D U-Net, and Tooth-Diffusion attenuate high-frequency content, with ratios of 0.067, 0.229, and 0.245, whereas Pseudo3D overestimates its amplitude (1.197). These complementary measurements show that UnImplant combines strong perceptual similarity with high-frequency texture amplitude close to the reference, addressing the tissue-appearance requirements of restored CBCT training inputs.

To further evaluate local texture preservation and continuity at restoration boundaries, we visually compare the restored region in a preoperative CBCT scan across axial, coronal, and sagittal planes (Fig.~\ref{fig:upstream_qualitative}). The 3D U-Net and Tooth-Diffusion outputs appear smoother within the marked regions, whereas pixel diffusion and UnImplant retain more visible texture. UnImplant also produces gradual transitions to the observed exterior across the displayed planes, consistent with its perceptual and boundary measurements. The quantitative and visual results support UnImplant for restoring perceptually similar tissue texture with gradual transitions to the observed surroundings.

\subsection{DCC and KAD Ablation}
To evaluate the complementary contributions of context conditioning during generation and direct tissue-feature injection during decoding, we conduct two groups of ablations: (i) module combinations (neither module, DCC alone, KAD alone, and both modules); and (ii) decoder variants (KAD and a 3D adaptation of the Asymmetric VQGAN decoder), with DCC retained.

\begin{table*}[!t]
\centering
\caption{Ablation of DCC and KAD and comparison of decoder variants for CBCT texture restoration.}
\label{tab:ablation}
\footnotesize
\setlength{\tabcolsep}{2.4pt}
\renewcommand{\arraystretch}{1.08}
\begin{tabular*}{\linewidth}{@{\extracolsep{\fill}}ccccccccccc@{}}
\toprule
 & & \multicolumn{3}{c}{Reconstruction fidelity} & \multicolumn{5}{c}{Perceptual quality} & Boundary continuity \\
\cmidrule(lr){3-5}\cmidrule(lr){6-10}\cmidrule(lr){11-11}
DCC & KAD & MAE $\downarrow$ & PSNR $\uparrow$ & SSIM $\uparrow$ &
LPIPS-ax $\downarrow$ & LPIPS-cor $\downarrow$ & LPIPS-sag $\downarrow$ & U-IDS $\uparrow$ & P-IDS $\uparrow$ &
Seam $\to 0$ \\
\midrule
--         & --             & 0.1347 & 21.35 & 0.322 & 0.0756 & 0.0884 & 0.0943 & 0.298 & 0.224 & 0.0309 \\
$\checkmark$ & --            & 0.1307 & 21.60 & 0.335 & 0.0725 & 0.0863 & 0.0929 & 0.284 & 0.186 & 0.0229 \\
--         & $\checkmark$     & 0.1329 & 21.39 & 0.331 & 0.0694 & 0.0840 & 0.0906 & \textbf{0.388} & \textbf{0.324} & 0.0105 \\
$\checkmark$ & $\checkmark$   & \textbf{0.1291} & \textbf{21.62} & \textbf{0.343} & \textbf{0.0666} & \textbf{0.0821} & \textbf{0.0894} & 0.364 & 0.301 & \textbf{0.0059} \\
\midrule
$\checkmark$ & Asym. & 0.1304 & 21.57 & 0.335 & 0.0682 & 0.0826 & 0.0904 & 0.352 & 0.297 & 0.0078 \\
\bottomrule
\end{tabular*}
\end{table*}

Table~\ref{tab:ablation} shows improvements from context use at either stage. Adding DCC improves MAE/PSNR/SSIM from 0.1347/21.35/0.322 to 0.1307/21.60/0.335 and reduces three-plane LPIPS and Seam. Adding KAD alone also improves reconstruction fidelity and LPIPS, achieves the highest U-IDS/P-IDS (0.388/0.324), and reduces Seam to 0.0105. Combining the modules yields the best MAE, PSNR, SSIM, and three-plane LPIPS among the evaluated variants, with Seam further reduced to 0.0059, an 80.9\% reduction from the baseline. These results support the complementarity of generation-stage conditioning and decoding-stage tissue guidance, with benefits spanning both reconstruction and boundary quality. With DCC retained, KAD also improves all reported metrics over the adapted asymmetric decoder, including Seam (0.0059 versus 0.0078). Decoder checkpoints are shared across DCC-disabled and DCC-enabled configurations, and KAD is adapted with DCC-generated latents.

\begin{table*}[!t]
\centering
\begin{minipage}{0.92\linewidth}
\caption{Effect of postoperative training inputs, implant masking, and different restoration methods on downstream localization using a fixed planning network.}
\label{tab:downstream}
\small
\setlength{\tabcolsep}{3pt}
\renewcommand{\arraystretch}{0.94}
\begin{tabular*}{\linewidth}{@{\extracolsep{\fill}}lccccc@{}}
\toprule
Training input & Entry (mm) $\downarrow$ & Apex (mm) $\downarrow$ &
Angle ($^\circ$) $\downarrow$ & Dice $\uparrow$ & SR$_{<5\mathrm{mm}}$ (\%) $\uparrow$ \\
\midrule
masked CBCT                & \underline{4.773} & \underline{4.708} & \textbf{11.467} & \textbf{0.4434} & \textbf{75.13} \\
Raw postoperative scan     & 8.639 & 8.777 & 37.052 & 0.0659 & 10.76 \\
Harmonic                   & 7.581 & 8.855 & 32.120 & 0.0504 & 7.76 \\
3D U-Net                   & 5.847 & 6.193 & 21.734 & 0.1907 & 35.10 \\
Tooth-Diffusion            & 7.520 & 7.820 & 26.110 & 0.1345 & 25.04 \\
\midrule
\textbf{UnImplant (Ours)}   & \textbf{3.684} & \textbf{3.822} & \underline{14.937} & \underline{0.3900} & \underline{68.08} \\
\bottomrule
\end{tabular*}
\end{minipage}
\end{table*}

\subsection{Effect of Restoration on Downstream Planning}
To evaluate how different upstream restoration methods affect downstream implant planning, we compare non-learned restoration (harmonic interpolation), regression-based restoration (3D U-Net), and diffusion-based restoration (Tooth-Diffusion and UnImplant). We additionally include raw postoperative scans and a mask-based registration-free baseline (masked CBCT), which masks implant-containing regions while retaining the original position annotations, following Fig.~\ref{fig:overview}(b). All configurations use the same 3D U-Net planning backbone and are evaluated on real preoperative CBCT.

Table~\ref{tab:downstream} shows that UnImplant yields the lowest mean Entry/Apex errors (3.684/3.822\,mm) across the evaluated training inputs. Although masked CBCT achieves higher Dice and SR$_{<5}$, these gains do not translate into lower mean endpoint errors. UnImplant reduces Entry/Apex errors by 22.8\% and 18.8\% relative to masked CBCT (4.773/4.708\,mm), supporting the value of restored local tissue texture in guiding precise implant localization. Among the restoration methods, UnImplant achieves the best results on all five planning metrics. Raw postoperative scans and harmonic restoration yield Dice scores of 0.0659 and 0.0504, while 3D U-Net and Tooth-Diffusion achieve 0.1907 and 0.1345, respectively. UnImplant increases Dice to 0.3900 and SR$_{<5}$ to 68.08\%. Relative to 3D U-Net restoration, it reduces Entry/Apex errors by 37.0\% and 38.3\%, lowers angular error from $21.734^\circ$ to $14.937^\circ$, and increases SR$_{<5}$ by 32.98 percentage points. These results support the effectiveness of UnImplant-restored training inputs for precise endpoint localization and their advantage over the compared restoration alternatives.

\subsection{Comparison of Downstream Planning Networks}
To evaluate whether UnImplant-restored postoperative scans improve implant localization across different downstream network architectures, we compare ten volumetric segmentation networks under three training regimes: Preop, using real preoperative CBCT; Restored postop, using UnImplant-restored postoperative CBCT; and Preop + restored postop, jointly using both data sources. All configurations are evaluated on the same real preoperative test set (Table~\ref{tab:downstream_architectures}). The networks comprise three groups: (i) CNN-based models (3D U-Net~\cite{cicek20163dunet}, DAF3D~\cite{wang2019daf3d}, V-Net~\cite{milletari2016vnet}, and 3D UX-Net~\cite{lee2023uxnet}); (ii) Transformer-based models (UNETR~\cite{hatamizadeh2022unetr}, UNETR++~\cite{shaker2024unetrpp}, SwinUNETR~\cite{hatamizadeh2022swinunetr}, and SwinUNETR-V2~\cite{he2023swinunetrv2}); and (iii) Mamba-based models (EM-Net~\cite{chang2024emnet} and SegMamba~\cite{xing2024segmamba}).

Table~\ref{tab:downstream_architectures} compares the three training regimes within each architecture. Compared with Preop, joint training improves Dice for seven of ten networks and reduces both Entry and Apex errors for nine of ten; compared with Restored postop, it improves Dice for all ten networks. These trends support the complementary value of restored postoperative and real preoperative training inputs across architecture families. Under joint training, UNETR++ achieves the highest Dice (0.4690), SegMamba the lowest Entry/Apex errors (2.709/2.979\,mm), and DAF3D the lowest angular error ($11.863^\circ$). DAF3D and SwinUNETR share the highest SR$_{<5}$ (77.25\%) in this regime. Using restored postoperative inputs alone, DAF3D achieves the highest Dice (0.4107), while 3D U-Net attains the lowest Entry/Apex errors (3.387/3.536\,mm), demonstrating that the same restored data support localization with different planning backbones.

\begin{figure}[!htbp]
\centering
\includegraphics[width=\linewidth]{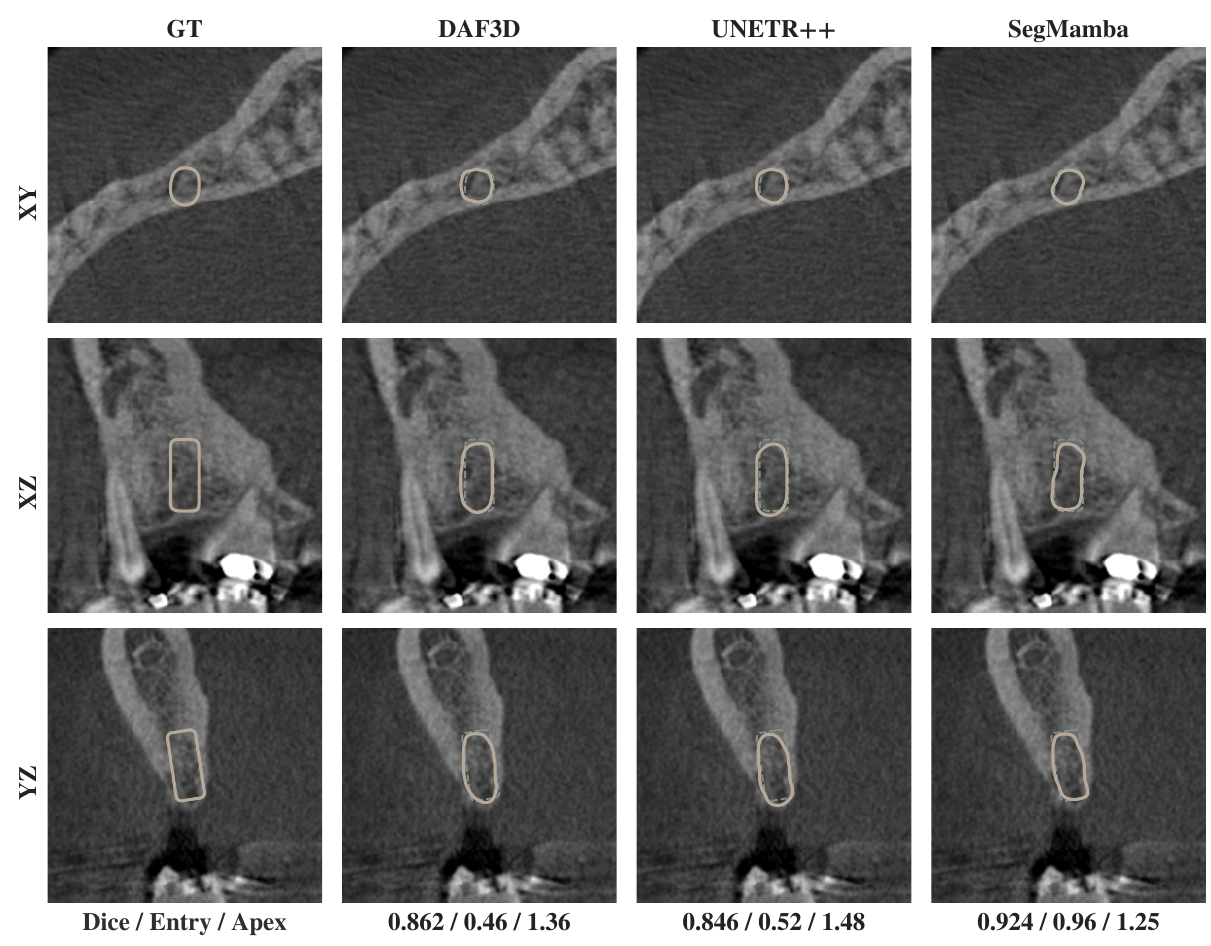}
\caption{Implant-position predictions on a real preoperative CBCT scan from Center~1. Rows show axial, coronal, and sagittal views; columns show the reference implant annotation (GT) and predictions from DAF3D, UNETR++, and SegMamba. Solid outlines indicate predictions and dashed outlines indicate GT in the model columns.}
\label{fig:downstream_qualitative}
\end{figure}

To further assess implant localization across planning backbones, we visualize predictions from DAF3D, UNETR++, and SegMamba on one real preoperative CBCT scan (Fig.~\ref{fig:downstream_qualitative}), representing CNN-, Transformer-, and Mamba-based architectures. Their Dice scores are 0.862, 0.846, and 0.924, respectively, with Entry/Apex errors of 0.46/1.36, 0.52/1.48, and 0.96/1.25\,mm. Across axial, coronal, and sagittal views, the predictions closely overlap the reference implant annotation. This example illustrates accurate localization across three architecture families using the proposed training-data construction framework.

\subsection{Zero-shot Cross-center Evaluation}
To evaluate cross-center transfer, we test 3D UX-Net, SwinUNETR, and SegMamba on preoperative CBCT from Center~3, which is excluded from restoration and downstream training. Table~\ref{tab:downstream_external} compares the three training regimes from Table~\ref{tab:downstream_architectures} with a Masked postop baseline that receives a reference-derived, site-centered mask on each test scan.

The masked baseline yields predictions with all three architectures, with Dice scores of 0.2306--0.2752 and SR$_{<5}$ of 30.30--33.33\%. Using unmasked test inputs, joint training improves all five metrics over Restored postop for each architecture. Jointly trained SwinUNETR achieves the highest SR$_{<5}$ (45.45\%), while jointly trained SegMamba achieves the highest Dice (0.2971). Both improve Dice and SR$_{<5}$ over their respective Preop models, supporting the use of restored postoperative training data for transfer to an unseen clinical center.

\section{Conclusion}
In this paper, we proposed a 3D texture restoration approach for generating image--label training pairs for dental implant planning. We pair each restored postoperative CBCT with its unchanged implant-position annotation, providing synthesized local tissue context without paired-scan registration. UnImplant implements this paradigm through 3D restoration. DCC guides latent generation with local and whole-jaw context, complemented by KAD, which directly injects observed tissue features as multiscale volumetric residuals during decoding. To support downstream evaluation, we introduced ImplantAtlas, a three-center CBCT dataset that will be publicly released. Experiments on ImplantAtlas demonstrate that restored postoperative data complement real preoperative training data, improving endpoint localization across multiple planning architectures and supporting generalization to an unseen center.

\clearpage

\begin{table*}[!p]
    \centering
    \begin{minipage}{0.92\linewidth}
    \caption{Internal implant localization across network architectures and training regimes.}
\label{tab:downstream_architectures}
    \small
    \setlength{\tabcolsep}{3pt}
    \renewcommand{\arraystretch}{0.94}
    
\begin{tabular*}{\linewidth}{@{\extracolsep{\fill}}llccccc@{}}
    \toprule
    \textbf{Model} &
    \textbf{Training regime} &
    \textbf{Dice} $\uparrow$ &
    \shortstack{\textbf{Entry}\\(mm) $\downarrow$} &
    \shortstack{\textbf{Apex}\\(mm) $\downarrow$} &
    \shortstack{\textbf{Angle}\\($^\circ$) $\downarrow$} &
    \shortstack{\textbf{SR$_{<5}$}\\(\%) $\uparrow$} \\
    \midrule
    
    \multirow{3}{*}{3D U-Net~{\scriptsize \cite{cicek20163dunet}}}
    & Preop & 0.3788 & 3.815 & 4.121 & 16.542 & 62.96 \\
    & Restored postop & 0.3800 & 3.387 & 3.536 & 13.861 & 66.67 \\
    & Preop + restored postop & 0.4472 & 3.246 & 3.698 & 13.637 & 74.07 \\
    \midrule
    
    \multirow{3}{*}{DAF3D~{\scriptsize \cite{wang2019daf3d}}}
    & Preop & 0.4603 & 3.704 & 4.146 & 12.329 & 76.72 \\
    & Restored postop & 0.4107 & 4.126 & 4.367 & 13.405 & 72.49 \\
    & Preop + restored postop & 0.4664 & 3.298 & 3.526 & \textbf{11.863} & 77.25 \\
    \midrule
    
    \multirow{3}{*}{UNETR++~{\scriptsize \cite{shaker2024unetrpp}}}
    & Preop & 0.4076 & 3.420 & 3.807 & 16.279 & 71.43 \\
    & Restored postop & 0.3412 & 3.507 & 3.604 & 18.010 & 64.02 \\
    & Preop + restored postop & 0.4690 & 2.840 & 3.305 & 14.312 & 75.13 \\
    \midrule
    
    \multirow{3}{*}{UNETR~{\scriptsize \cite{hatamizadeh2022unetr}}}
    & Preop & 0.2917 & 6.499 & 6.747 & 23.323 & 50.79 \\
    & Restored postop & 0.3430 & 3.848 & 4.188 & 15.120 & 64.55 \\
    & Preop + restored postop & 0.3946 & 3.852 & 4.367 & 16.013 & 68.25 \\
    \midrule
    
    \multirow{3}{*}{V-Net~{\scriptsize \cite{milletari2016vnet}}}
    & Preop & 0.3162 & 5.676 & 5.765 & 22.167 & 59.79 \\
    & Restored postop & 0.3728 & 4.735 & 4.891 & 17.293 & 72.49 \\
    & Preop + restored postop & 0.4466 & 3.422 & 3.674 & 18.679 & 76.72 \\
    \midrule
    
    \multirow{3}{*}{EM-Net~{\scriptsize \cite{chang2024emnet}}}
    & Preop & 0.2374 & 4.885 & 5.085 & 22.513 & 46.56 \\
    & Restored postop & 0.2477 & 4.085 & 4.542 & 20.933 & 48.15 \\
    & Preop + restored postop & 0.3175 & 3.896 & 4.610 & 19.594 & 53.97 \\
    \midrule
    
    \multirow{3}{*}{3D UX-Net~{\scriptsize \cite{lee2023uxnet}}}
    & Preop & 0.4636 & 3.861 & 4.430 & 16.491 & 72.49 \\
    & Restored postop & 0.2903 & 5.498 & 6.089 & 29.581 & 50.26 \\
    & Preop + restored postop & 0.4463 & 3.116 & 3.561 & 18.177 & 72.49 \\
    \midrule

 \multirow{3}{*}{SegMamba~{\scriptsize \cite{xing2024segmamba}}}
    & Preop & \textbf{0.4761} & 2.881 & 3.473 & 15.709 & \textbf{78.31} \\
    & Restored postop & 0.2265 & 3.749 & 4.696 & 25.953 & 37.04 \\
    & Preop + restored postop & 0.4452 & \textbf{2.709} & \textbf{2.979} & 14.996 & 73.54 \\
    \midrule
    \multirow{3}{*}{SwinUNETR~{\scriptsize \cite{hatamizadeh2022swinunetr}}}
    & Preop & 0.4223 & 3.082 & 3.511 & 14.670 & 69.31 \\
    & Restored postop & 0.3310 & 4.601 & 5.169 & 20.269 & 59.26 \\
    & Preop + restored postop & 0.4567 & 2.822 & 3.105 & 12.747 & 77.25 \\
    \midrule
    \multirow{3}{*}{SwinUNETR-V2~{\scriptsize \cite{he2023swinunetrv2}}}
    & Preop & 0.4567 & 2.795 & 3.147 & 13.637 & 74.60 \\
    & Restored postop & 0.2739 & 4.541 & 5.048 & 24.781 & 49.21 \\
    & Preop + restored postop & 0.4278 & 3.487 & 3.952 & 16.307 & 71.43 \\
    \bottomrule
    \end{tabular*}
    \end{minipage}
\end{table*}

\begin{table*}[!p]
    \centering
    \begin{minipage}{0.92\linewidth}
    \caption{Zero-shot implant localization at Center~3 across training regimes.}
\label{tab:downstream_external}
    \small
    \setlength{\tabcolsep}{3pt}
    \renewcommand{\arraystretch}{0.94}
    
\begin{tabular*}{\linewidth}{@{\extracolsep{\fill}}llccccc@{}}
    \toprule
    \textbf{Model} &
    \textbf{Training regime} &
    \textbf{Dice} $\uparrow$ &
    \shortstack{\textbf{Entry}\\(mm) $\downarrow$} &
    \shortstack{\textbf{Apex}\\(mm) $\downarrow$} &
    \shortstack{\textbf{Angle}\\($^\circ$) $\downarrow$} &
    \shortstack{\textbf{SR$_{<5}$}\\(\%) $\uparrow$} \\
    \midrule

    \multirow{4}{*}{3D UX-Net~{\scriptsize \cite{lee2023uxnet}}}
    & Preop & 0.2699 & 4.832 & 4.513 & 19.276 & 42.42 \\
    & Masked postop & 0.2649 & 6.002 & 4.202 & 21.232 & 33.33 \\
    & Restored postop & 0.1799 & 8.779 & 7.567 & 27.526 & 27.27 \\
    & Preop + restored postop & 0.2410 & 5.910 & 6.039 & 24.797 & 33.33 \\
    \midrule
    \multirow{4}{*}{SwinUNETR~{\scriptsize \cite{hatamizadeh2022swinunetr}}}
    & Preop & 0.2542 & 5.617 & 6.100 & 25.793 & 42.42 \\
    & Masked postop & 0.2752 & 13.517 & 12.560 & 21.265 & 30.30 \\
    & Restored postop & 0.2459 & 8.889 & 7.694 & 23.681 & 42.42 \\
    & Preop + restored postop & 0.2813 & \textbf{4.105} & \textbf{3.995} & 17.963 & \textbf{45.45} \\
    \midrule
    \multirow{4}{*}{SegMamba~{\scriptsize \cite{xing2024segmamba}}}
    & Preop & 0.2498 & 7.644 & 7.042 & 24.976 & 24.24 \\
    & Masked postop & 0.2306 & 5.589 & 5.159 & 21.700 & 30.30 \\
    & Restored postop & 0.1105 & 8.062 & 8.408 & 35.497 & 12.12 \\
    & Preop + restored postop & \textbf{0.2971} & 6.143 & 4.449 & \textbf{16.229} & 39.39 \\

    \bottomrule
    \end{tabular*}
    \end{minipage}
\end{table*}

\clearpage

{\small
\bibliographystyle{ieee_fullname}
\bibliography{references}
}
\end{document}